\documentclass[letterpaper]{article} 
\usepackage{aaai2027}  
\usepackage[hyphens]{url}  
\usepackage{graphicx} 
\usepackage{natbib}  
\usepackage{amsmath,amssymb}
\usepackage{bm}
\usepackage{multirow}
\usepackage{caption} 
\usepackage{algorithm}
\usepackage{algorithmic}

\usepackage{newfloat}
\usepackage{listings}
\DeclareCaptionStyle{ruled}{labelfont=normalfont,labelsep=colon,strut=off} 
\floatstyle{ruled}
\newfloat{listing}{tb}{lst}{}
\floatname{listing}{Listing}

\usepackage{booktabs}
\newcommand{\best}[1]{\textbf{#1}}
\newcommand{\sbest}[1]{\underline{#1}}
\newcommand{\tbest}{}

\title{SwiftCrafter: Convergence-Aware Token Routing for Efficient LiDAR-Guided \\Driving Scene Reconstruction}
\author{
    Zheng Fang\textsuperscript{\rm 1}\thanks{Equal contribution. 
    \textsuperscript{\textdaggerdbl}Project leader. 
    \textsuperscript{\textdagger}Corresponding author.},
    Hongyang He\textsuperscript{\rm 1}\footnotemark[1],
    Daizong Liu\textsuperscript{\rm 2}, 
    Yundi Hong\textsuperscript{\rm 1},
    Xuanyu Liu\textsuperscript{\rm 1\textdaggerdbl}, \\ 
    Zehua Du\textsuperscript{\rm 3},
    Ruohan Zhang\textsuperscript{\rm 1\textdagger}
}
\affiliations{
    \textsuperscript{\rm 1}University of Warwick,
    \textsuperscript{\rm 2}Wuhan University,
    \textsuperscript{\rm 3}Qingdao University of Science and Technology\\
    \{zheng.fang.6, xuanyu.liu, ruohan.zhang.2\}@warwick.ac.uk 
}

\begin{document}

\maketitle

\begin{abstract}

High-fidelity driving scene reconstruction relies on photorealistic novel-view supervision, yet existing diffusion-based methods incur substantial computational costs due to uniform denoising across spatial regions, ignoring the heterogeneous convergence behavior of visual tokens during denoising. We propose \textbf{SwiftCrafter}, a convergence-aware token routing framework for efficient LiDAR-guided driving scene reconstruction. We observe that visual tokens exhibit highly \textbf{non-uniform convergence patterns} along flow-matching trajectories: structurally simple or mildly corrupted regions often converge rapidly, whereas severely degraded regions require sustained refinement. Based on this, we introduce a \textbf{lightweight router} that dynamically identifies temporarily converged tokens and allows them to bypass expensive Diffusion Transformer (DiT) inference, while reactivating them when further refinement is needed. 
This adaptive routing strategy reduces redundant computation while mitigating geometric degradation caused by spatially uniform denoising.
To preserve geometric consistency, we further propose \textbf{Modal-Decoupled Attention (MDA)}, which injects pixel-aligned LiDAR priors into artifact latents without corrupting geometric features.
Combined with \textbf{KV-cache} to avoid repeated LiDAR features computation, SwiftCrafter efficiently synthesizes high-quality novel views for additional reconstruction supervision.
Extensive experiments on driving datasets demonstrate that SwiftCrafter substantially reduces latency and memory footprints while preserving or enhancing geometric fidelity. 
\end{abstract}

\section{Introduction}

The reconstruction of dynamic driving scenes holds immense potential for creating unlimited test cases and unifying sensor data for autonomous driving simulations. Recent advances in Neural Radiance Fields (NeRF) \cite{yang2024emernerf} and 3D Gaussian Splatting (3DGS) \cite{kerbl20233d, yan2024street} have demonstrated impressive rendering capabilities. Nevertheless, these methods heavily rely on the original ego-centric trajectories, suffering from severe geometric degradation and background corruption when rendering novel views.

\begin{figure}
    \centering
    \makebox[1\linewidth][c]{
    \includegraphics[width=1\linewidth]{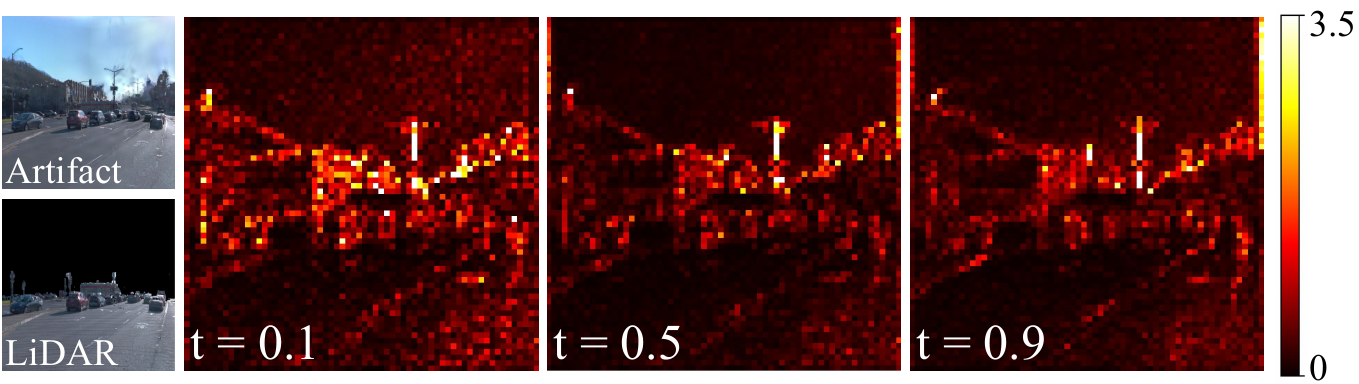}} 
    \caption{
    Velocity field visualization of the flow matching model. The velocity field exhibits significant spatial heterogeneity and evolves considerably over timesteps.
    }
    \label{fig:velocity}
\end{figure}

To alleviate this, recent methods employ diffusion models as \textbf{generative priors} to provide novel view supervision. For instance, StreetCrafter \cite{yan2025streetcrafter} achieves precise camera control via video diffusion model but demands immense computational resources, requiring up to 55 GB of GPU memory for a mere 15-frame clip, while its three-stage diffusion pipeline can take up to 45 minutes to generate a 100-frame video on an A100 GPU. While DIFIX3D+ \cite{wu2025difix3d+} mitigates the latency bottleneck by reformulating video generation as one-step image generation with a U-Net backbone, yet its \textbf{dense computation paradigm} fundamentally limits further efficiency gains. Specifically, driving scenes exhibit strong \textbf{spatial heterogeneity}: mildly corrupted or visually simple regions (e.g., sky and flat roads) are converge faster during denoising, whereas severely corrupted or high-frequency artifacts (e.g., corrupted text and lane markings) require deep, iterative refinement.

In this work, we present \textbf{SwiftCrafter}, which redesigns the generation pipeline by replacing rigid dense computation with \textbf{adaptive Diffusion Transformer} under flow matching framework. Our core insight stems from the dynamics of the flow matching. As illustrated in Figure~\ref{fig:velocity}, regions approaching the target distribution exhibit near-zero velocity and require minimal updates at specific timesteps. Building on this observation, we train a router module to dynamically estimate token-wise update importance. Tokens with negligible predicted updates temporarily bypass DiT computation and can be reactivated in later timesteps when further refinement is needed, resulting in \textbf{non-monotonic sparse computation}. This adaptive routing avoids redundant computation \cite{fang2022fast,fang2025low,li2025lion,li2026semanticvla} on \textbf{temporarily converged regions} while allowing deferred refinement when necessary, thereby improving efficiency without sacrificing geometric fidelity.

Furthermore, driving scene reconstruction is inherently a \textbf{multi-modal generation} problem, where high-quality rendering requires strong \textbf{geometric constraints} to preserve structural consistency \cite{wang2026embedding}. To provide reliable geometric guidance, we leverage \textbf{LiDAR point clouds} as an explicit conditioning signal. Following prior observations \cite{yan2025streetcrafter}, projected LiDAR renderings offer precise pixel-level geometric priors despite being sparse and incomplete, effectively encoding scene structure and camera pose in image space. To leverage projected LiDAR point clouds as explicit, pixel-aligned geometric priors, we introduce a \textbf{modal-decoupled attention}. This mechanism ensures that geometric cues are accurately injected into the active visual tokens for precise structural correction, without allowing the noise from the artifacts to disrupt the LiDAR signal itself.

In practical application, SwiftCrafter serves as a powerful prior for dynamic scene reconstruction. When static backgrounds and dynamic scene actors are modeled using 3DGS, rendering from novel camera trajectories often produces severe artifacts. By feeding these artifact-corrupted renderings alongside LiDAR projections into SwiftCrafter, we synthesize photorealistic and geometrically consistent novel views. These generated views then act as \textbf{additional supervision} for the scene Gaussians, progressively expanding the valid viewpoint range of the 3DGS representation.

The principal contributions of this work include:
\begin{itemize}
\item We propose a \textbf{convergence-aware} token routing framework that enables \textbf{non-monotonic} token activation across timesteps, significantly reducing redundant computation while preserving geometric fidelity.
\item We introduce a LiDAR-guided \textbf{modal-decoupled attention} mechanism. It injects pixel-aligned \textbf{geometric priors} into the artifact representation, ensuring precise structural correction during the efficient generation process.
\item Extensive experiments on multiple driving datasets demonstrate that SwiftCrafter substantially reduces inference latency while maintaining or improving synthesis quality and reconstruction fidelity.
\end{itemize}

\ifdefined\aaaianonymous
\else
\section{Related Work}
\subsection{Diffusion Models}
Diffusion models, originally introduced by \cite{sohl2015deep}, have become the dominant paradigm for high-fidelity image synthesis, offering more stable training than GAN-based approaches \cite{goodfellow2020generative,huang2026warpgan} with the probabilistic optimization scheme \cite{ho2020denoising}. The Latent Diffusion Model (LDM) \cite{rombach2022high} reduces computational demands by operating in latent space. Transformer-based architectures \cite{SD3,flux,chen2026d3} further enhance scalability and long-range dependency modeling. Meanwhile, Rectified Flow \cite{lipman2022flow,liu2023instaflow} enables fewer denoising steps without degrading quality. To better support downstream reconstruction task, existing works \cite{kwak2024vivid,yan2025streetcrafter,gu2026principal} incorporate additional control priors to achieve controllable novel view synthesis, but often incur substantial computational overhead and low precision. Our method leverages LiDAR prior and convergence-aware routing to achieve efficient and structurally consistent driving scene generation.

\subsection{Driving Scene Reconstruction}
Driving scene reconstruction has benefited from powerful scene representations such as Neural Radiance Fields (NeRF) \cite{mildenhall2021nerf} and 3D Gaussian Splatting (3DGS) \cite{kerbl20233d}. Unlike static scenes, driving environments contain dynamic traffic participants, making reconstruction more challenging. Recent methods such as EmerNeRF \cite{yang2024emernerf}, StreetGaussians \cite{yan2024street}, NeuRAD \cite{tonderski2024neurad}, and SplatAD \cite{hess2025splatad} model dynamic scenes by separating static backgrounds from moving actors, enabling high-quality rendering on observed trajectories. However, their performance remains limited by trajectory-specific supervision and degrades significantly on novel viewpoints, often producing artifacts and geometric distortion.

\subsection{Diffusion Prior for Scene Reconstruction}
To improve novel view quality, recent works leverage diffusion models as generative priors for photorealistic supervision. Video diffusion-based methods, such as StreetCrafter \cite{yan2025streetcrafter}, DriveDreamer4D \cite{zhao2025drivedreamer4d}, and ReconDreamer \cite{ni2025recondreamer}, improve reconstruction quality but suffer from substantial memory and inference costs. More efficient image diffusion methods, including DIFIX3D+ \cite{wu2025difix3d+} and LidarPainter \cite{ji2026lidarpainter}, alleviate computational bottleneck but remain limited in severely corrupted regions due to one-step denoising paradigm struggles to handle the spatially non-uniform corruption patterns in artifact renderings, where severely degraded regions demand more iterative refinement. Furthermore, existing methods allocate dense and uniform computation across all spatial regions, overlooking the heterogeneous refinement requirements of different visual tokens. 

\fi

\begin{figure*}[!t]
\centering
	\includegraphics[width=1.0\textwidth]{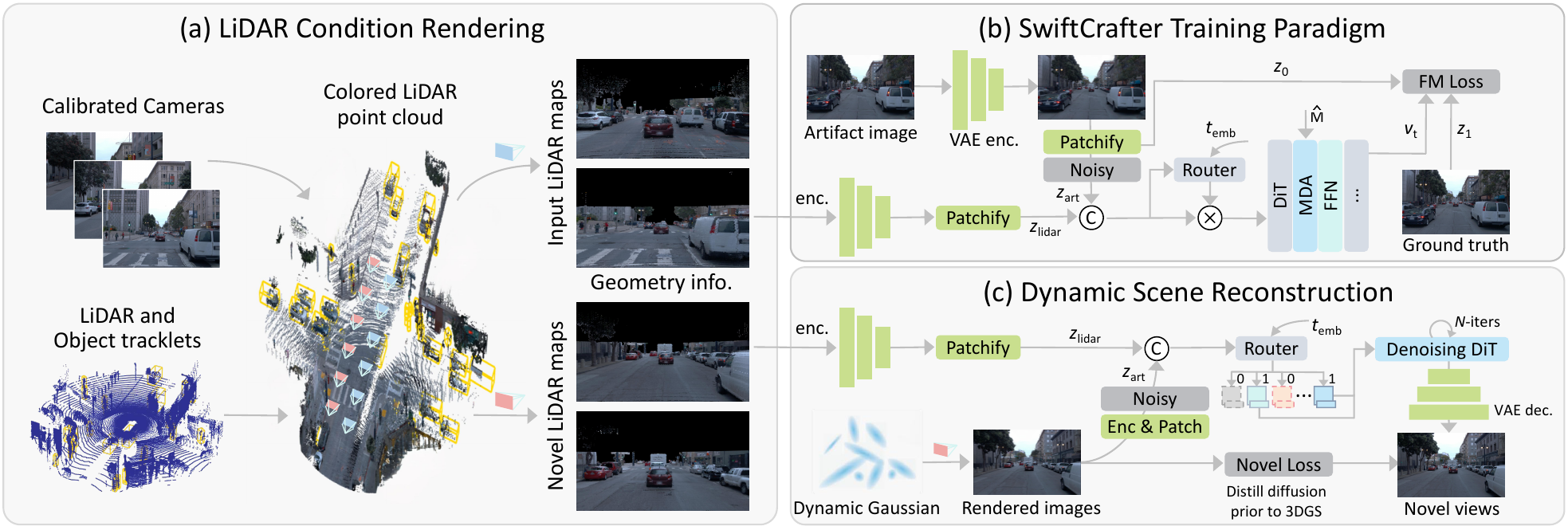} 
	\caption{Overview of our proposed SwiftCrafter for driving scene reconstruction. During training, the router generates masks from artifact and timestep embeddings to zero out converged tokens, enabling end-to-end training. During inference, temporarily converged tokens bypass the current denoising step with their velocities set to zero.}
    \label{fig:overview}
\end{figure*}

\section{Method}
The overall pipeline of SwiftCrafter is illustrated in Figure~\ref{fig:overview}. Given a set of driving scene captures, we first train a dynamic 3DGS representation on the original trajectory. Once stabilized, we render novel view images (which contain artifacts) along with corresponding LiDAR point cloud renderings. Both renderings are fed into the fine-tuned diffusion model equipped with the proposed convergence-aware router. The router dynamically determines which tokens require active at each denoising step, while skipped tokens have their velocity prediction set to zero. The generated clean images serve as novel view supervision to further train the scene Gaussians, improving reconstruction quality on shifted trajectories.

\subsection{LiDAR-Guided Novel View Synthesis}
The rendered LiDAR images are sparse but preserve the foundational structural semantics of the scene, explicitly delineating key components such as road boundaries, lane markings, vehicle contours, and building facades. These structural footprints serve as explicit spatial priors \cite{li2026consisvla} to guide the model in maintaining geometric consistency.

\paragraph{Rendering LiDAR Condition.} To provide structural guidance on novel views, we render LiDAR point clouds as 2D condition images. In a driving sequence with $N$ frames, LiDAR points falling within $M$ actor bounding box annotations form actor point clouds $\left \{\mathbf{P}_i^a \right \}_{i=0}^{M-1}$, while the remaining points form per-frame background point clouds $\left \{\mathbf{P}_i^b \right \}_{i=0}^{N-1}$. 
For background rendering at camera pose $\mathbf{C}_t$, we aggregate $\left \{\mathbf{P}_i^b \right \}_{i=0}^{N-1}$ within a temporal window of size $l$ into a unified point cloud $\mathbf{P}^l$ in world coordinates and perform point rasterization under $\mathbf{C}_t$. For actor rendering, the complete-sequence actor point clouds $\left \{\mathbf{P}_i^a \right \}_{i=0}^{M-1}$ are transformed to their positions at frame time $t$ based on bounding box annotations and rasterized separately. The background and actor renderings are composited to form the final LiDAR condition map $\bm{I}^\text{lidar}$.

\paragraph{Modal-Decoupled Attention.} 
Given an artifact rendering $\bm{I}^\text{art}$ and corresponding LiDAR rendering $\bm{I}^\text{lidar}$, we input them into the VAE encoder $\varepsilon$ to obtain latent states $\bm{z} \in \mathbb{R}^{D}$:
\begin{equation}
\bm{z}^\text{art}=\varepsilon\left( \bm{I}^\text{art} \right), \quad \bm{z}^\text{lidar}=\varepsilon^* \left( \bm{I}^\text{lidar} \right).
\end{equation}
In SwiftCrafter, DiT takes the artifact latent feature $\bm{z}^\text{art}$ as input instead of random Gaussian noise, and $\bm{z}^\text{lidar}$ is fed as condition. The model learns through modal-decoupled attention (MDA) to extract structural cues from LiDAR for correcting corrupted regions. Specifically, the computation process of artifact embedding $\bm{z}^{\mathrm{art}}$ can be formulated as:
\begin{equation}
\bm{z}^{\mathrm{art}} = \text{Softmax}\Big ( \frac{\mathbf{Q}^\text{art}\left [ \mathbf{K}^\text{art},\mathbf{K}^\text{lidar} \right ]^{\top } }{\sqrt{d} } \Big ) \left [ \mathbf{V}^\text{art},\mathbf{V}^\text{lidar} \right ].
\end{equation}
For LiDAR embedding, the standard self-attention is used:
\begin{equation}
\bm{z}^{\mathrm{lidar}} = \text{Softmax}\Big ( \frac{\mathbf{Q}^\text{lidar}\left [\mathbf{K}^\text{lidar} \right ]^{\top } }{\sqrt{d} }  \Big ) \mathbf{V}^\text{lidar}.
\end{equation}
This paradigm ensures that information flows from the LiDAR condition to the artifact latent space, and that the condition signal will not be disrupted by the noise from the artifacts. We initialize VAE and DiT from FLUX.1-schnell \cite{flux}, and train LiDAR LoRA modules \cite{hu2022lora} applied on them to adapt LiDAR condition and cross-modal learning. Meanwhile, we train an additional Denoise LoRA module on artifact embeddings to learn the mapping from artifact to clean latent representations.

\subsection{Convergence-Aware Token Routing}

Following the assumption of \cite{wu2025difix3d+}, the artifacts in the image can be regarded as a form of alternative noise. This results in the tokens requiring different sampling processes to approximate the true distribution. In addition, for areas with a single distribution, such as the sky or a flat street, it is easier to approach the target distribution compared to areas with complex details, such as moving vehicles and pedestrians. Therefore, for tokens with different signal-to-noise ratios, theoretically they should undergo denoising at different timesteps. Excessive denoising not only increases the computational load, but also poses risks of disrupting the spatial structure and generating structural illusions.

To address the above issues, we introduce a lightweight router module before the DiT. The router generates a binary mask $\hat{\mathbf{M}} \in \left \{ 0,1 \right \}$ for each token, where ``0'' and ``1'' mean skip and keep according token. The mask generation process is data-driven, enabling timestep-level routing and adaptive decision-making based on input artifact latent features. After artifact tokens and accordingly LiDAR tokens are filtered by the router, they are input into DiT for velocity prediction and update the current state:
\begin{equation}
\bm{z}^j_{t_{i+1}} = \left\{ \bm{z}^j_{t_i} + v^j_{t_i} \cdot dt, \ \text{if} \ \  \hat{\mathbf{M}}^j=1; \ \text{else} \ \ \bm{z}^j_{t_i} \right\},
\end{equation}
where $v^j_{t_i}$ is the velocity for the $j$-th token. Skipped tokens do not need to be involved in the calculation, thereby reducing the inference delay.

\paragraph{Token Router Structure.} At each timestep $t$, we employ a lightweight router to adaptively predict the converged tokens. The input of the router $\bm{h} \in \mathbb{R}^{N \times 2D}$ concatenates the current artifact tokens $\bm{z}^\text{art}_{t} \in \mathbb{R}^{N \times D}$ and the timestep embedding $E(t) \in \mathbb{R}^D$ on the embedding dimension:
\begin{equation}
\bm{h}_{t,i}=\left [ \bm{z}^\text{art}_{t,i}, E(t) \right ] \in \mathbb{R}^{2D}, \quad i \in \left[1,N \right]. 
\end{equation}
The effectiveness of the router stems fundamentally from the complementary spatial and temporal information~\cite{fang2025flexcontrol}. 
The artifact tokens $\bm{z}^\text{art}_t$ reflect the severity of remaining artifacts
and the local multi-modal alignment, while the timestep embedding $E(t)$ provides global awareness of denoising stages.
By combining the above features, the router assesses the zero-velocity tokens based on both local restoration quality and global integration progress.

The router is a two-layer MLP with bottleneck structure (scaling factor is set to 64) that outputs probability vector $\bm{p}_t$ to skipping / keeping the tokens:
\begin{equation}
\bm{p}_t=\text{Softmax}(\text{MLP}(\bm{h}_t)) \in \mathbb{R}^{N \times 2},
\end{equation}
where $\bm{p}_{t,i}[0]$ denotes the probability of skipping the $i$-th token and $\bm{p}_{t,i}[1]$ is the probability of keeping it. Then the decision mask $\mathbf{M}$ is sampled from $p_t$. However, the binary mask $\mathbf{M}$ is non-differentiable during the training procedure. To make the mask prediction process continuous for gradient circulation, we apply the Gumbel-Softmax with Straight-Through Estimator (STE) \cite{fang2026dynfusion} to sample discrete mask $\hat{\mathbf{M}}$ from $p_t$ while maintaining differentiability:
\begin{equation}
\hat{\mathbf{M}}=\text{Gumbel-Softmax}(\bm{p}_t)_{[:,1]} \in \left \{0, 1\right \}^N.
\end{equation}
Here, we use a fixed index ``1" to get the differentiable mask, and the mask acts on the tokens at the corresponding positions of both artifact and LiDAR embedding simultaneously.

\paragraph{Parallel Training via Attention Masking.} The predicted mask is unstructured and varies with samples and timesteps, where the quantity and index of the kept tokens are different. Therefore, simply discarding the tokens with $\hat{\mathbf{M}}=0$ would result in a non-uniform token number for samples within a batch, which makes it hard to parallelize the training. Thus, we have to keep the token number fixed while cutting off the route of the information flow from the skipped tokens to the kept ones. However, merely zero-out the skipped tokens is impracticable due to the Softmax operation in calculation of the attention score. For this, we design an attention masking mechanism to eliminate the effects of the skipped tokens:
\begin{equation}
\mathbf{A}=\mathbf{Q}\mathbf{K}^\top /\sqrt{d} \in \mathbb{R}^{N \times M}, \ \ \
\end{equation}
\begin{equation}
\mathbf{A}^*_{i,j}=\frac{\text{exp}(\mathbf{A}_{i,j})\cdot \hat{\mathbf{M}}_{\phi(j)}}{ {\textstyle \sum_{k=1}^{M}} \text{exp}(\mathbf{A}_{i,k})\cdot \hat{\mathbf{M}}_{\phi(k)}},
\end{equation}
where $\phi(x)=((x-1)\bmod N)+1$ maps the index to the valid mask. By adding the mask to the Softmax computation, the tokens with mask ``0" will not contribute to others. Thus, the output attention score $\mathbf{A}^*$ is equivalent to the attention score calculated by directly removing the skipped tokens.

\paragraph{Computation-Aware Diffusion Losses.} We supervise our SwiftCrafter with flow matching loss \cite{lipman2022flow,li2026unimpa}. Given a dataset $\mathcal{D}$, which consists of tuples of artifact rendering $\bm{I}^\text{art}$, LiDAR rendering $\bm{I}^\text{lidar}$, and ground truth image $\bm{I}^\text{gt}$. The loss function can be formulated as: 
\begin{equation}
 \mathcal{L}_\text{FM}= \mathbb{E}_{t\sim\mathcal{U}(0,1)}\left \| v_\theta (\bm{z}_t,t,\bm{I}_\text{lidar})-u_t \right \|_2^2, 
\end{equation}
where $\bm{z}_t$ denotes the position of data points at timestep $t$, $v_{\theta}$ refers to the velocity learned by the model, and $u_t$ represents the actual vector field transporting the artifact distribution to the clean distribution. In addition, we introduce cost loss to regulate computational overhead to the desired sparsity $\alpha$:
\begin{equation}
\mathcal{L}_\text{cost}=\frac{1}{\left | \mathcal{D}_{\text{batch}} \right |}\sum_{d\in \mathcal{D}_{\text{batch}}} \Big(\frac{\mathbf{F}^{t_d}_{\text{swift}}}{\mathbf{F}_{\text{uniform}}}-\alpha \Big)^2,
\end{equation}
where $\mathbf{F}^{t_d}_{\text{swift}}$ and $\mathbf{F}_{\text{uniform}}$ represent the floating-point operations (FLOPs) of our token adaptive method and the vanilla method. We combine both to introduce the final loss term:
\begin{equation}
L_{\theta}=\mathcal{L}_\text{FM} + \lambda_\text{cost}\mathcal{L}_\text{cost},
\end{equation}
where $\lambda_\text{cost}$ serves as the scaling factor of the cost loss and is set to 1.0 by default.

\begin{figure}
    \centering
    \makebox[1\linewidth][c]{
    \includegraphics[width=1\linewidth]{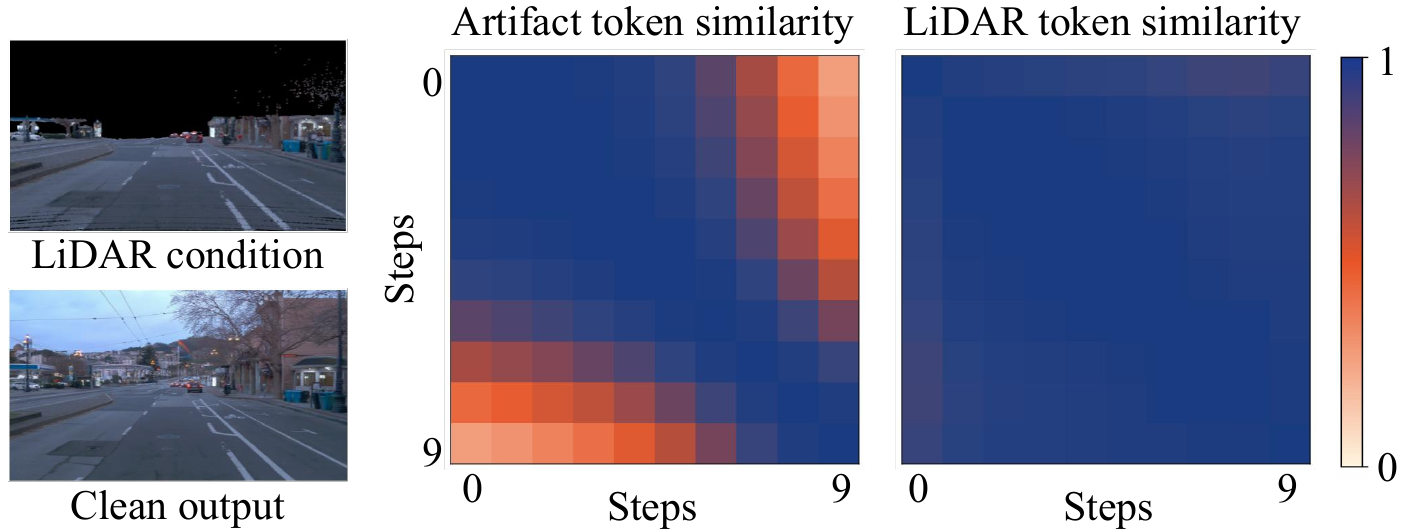}} 
    \caption{Feature similarity across denoising steps. Artifact tokens exhibit substantial variation across denoising steps (left), whereas LiDAR tokens remain highly consistent throughout the sampling process (right).
    }
    \label{fig:cosine}
\end{figure}

\subsection{Efficient Inference via KV-cache}
To further reduce the inference latency of SwiftCrafter, we introduce KV-cache for LiDAR tokens. Benefiting from the modal-decoupled attention design, the processes of LiDAR condition feature extraction and artifact removal are disentangled. As a result, LiDAR tokens do not receive information from artifact tokens during iterative denoising, leading to highly consistent representations across timesteps, as shown in Figure~\ref{fig:cosine}. We quantify this consistency by measuring the cosine similarity of tokens across denoising steps. Therefore, we precompute and cache the corresponding Key-Value (KV) pairs in a KV bank and reuse them in subsequent timesteps. This approach avoids $N$-fold repeated computations across denoising steps while preserving generation quality and improving model scalability.

\subsection{Scene Reconstruction via Novel Guidence}
Since driving data is captured along a single trajectory, the Gaussians lack multi-view supervision and produce severe artifacts when rendered from novel views. To address this issue, we distill the generative priors of SwiftCrafter into a more consistent 3DGS \cite{kerbl20233d} representation for real-time rendering.

\paragraph{Scene Decomposition.} To model dynamic driving scene, we adopt the decomposed dynamic scene reconstruction framework \cite{yan2024street}, where the scene background and each moving traffic participant are modeled separately with 3DGS to enable scene editing. The background is modeled as a set of Gaussian primitives in world coordinates. Each moving actor $v$ is modeled as an independent set of Gaussians $\mathcal{G}_v$ optimized in a local canonical frame. Given the SE(3) pose $\bm{T}^t_v=(\bm{R}^t_v,\bm{t}^t_v)$ at frame time $t$, the actor Gaussians are transformed to world coordinates by:
\begin{equation}
\hat{\bm{\mu}}_v= \bm{R}^t_v \bm{\mu}_v  + \bm{t}_v, \quad \hat{\bm{R}}_v = \bm{R}^t_v \bm{r}_v^\text{mat},
\end{equation}
and rendered jointly with the background via alpha-blending.

Pixel colors are then accumulated through front-to-back alpha compositing over $\mathcal{N}$ depth-sorted primitives:
\begin{equation}
\bm{C}=\sum_{i \in \mathcal{N}} \bm{c}_i \alpha_i \prod_{j=1}^{i-1} (1-\alpha_j).
\end{equation}
where $\bm{C}_i$ is the view-dependent color decoded from the SH coefficients and $\alpha_i$ is the product of the evaluated 2D Gaussian and the learned opacity. 

\paragraph{Reconstruction Process.} We first train the background and actor Gaussians exclusively on the original trajectory using real captures as supervision for $T_s$ iterations to stabilize the 3D representations. Then we render images on shifted trajectories (lateral and vertical lane shifts) from the Gaussians, producing artifact-corrupted novel views. These artifact renderings, together with LiDAR renderings on the same novel views, are processed through SwiftCrafter to generate high-fidelity novel view guidance. We then continue to train Gaussians to the final iteration $T_e$ using both the original captures and the generated novel guidance, with a sampling probability $p_\text{novel}$ to select novel guidance in each training iteration. This process can be repeated for multiple rounds to progressively expand the view range and improve the quality of novel view renderings.

\paragraph{Reconstruction Losses.} Both the original trajectory and novel views are supervised with a combination of L1, SSIM, LPIPS losses and an auxiliary regularization term $\mathcal{L}_g$ that includes sky mask and moving object constraints following \cite{ji2026lidarpainter, yan2025streetcrafter}. For the original trajectory with ground truth captures:
\begin{equation}
\mathcal{L}_\text{origin}= \lambda_1 \mathcal{L}_1 + \lambda_\text{SSIM} \mathcal{L}_\text{SSIM} + \lambda_\text{LPIPS} \mathcal{L}_\text{LPIPS} + \mathcal{L}_g.
\end{equation}
For novel views supervised by SwiftCrafter guidance, we apply a scaling coefficient $\lambda_\text{novel}$:
\begin{equation}
\mathcal{L}_\text{novel}= \lambda_\text{novel} (\lambda_1 \mathcal{L}_1 + \lambda_\text{SSIM} \mathcal{L}_\text{SSIM} + \lambda_\text{LPIPS} \mathcal{L}_\text{LPIPS} + \mathcal{L}_g).
\end{equation}
In our implementation, $\lambda_\text{novel}$ is set to 0.2, $\lambda_1$ and $\lambda_\text{LPIPS}$ are set to 1.0, $\lambda_\text{SSIM}$ is set to 0.2 in $\mathcal{L}_\text{origin}$ and 0.1 in $\mathcal{L}_\text{novel}$.

\section{Experiments}
In this section, we conduct extensive experiments to verify the effective and efficacy of proposed SwiftCrafter. More implementation details are listed in Appendix B.

\paragraph{Datasets.} 
Our SwiftCrafter is trained on 100 sequences of Waymo Open Dataset \cite{sun2020scalability} and nuScenes \cite{caesar2020nuscenes} including 5,000 frames. To evaluate the novel view synthesis ability, we select 15 sequences from Waymo, 5 sequences from PandaSet \cite{xiao2021pandaset}, and 10 sequences from nuScenes as test set.

\paragraph{Implementation Details.} 
SwiftCrafter is initialized from FLUX.1-schnell \cite{flux} and trained with the Adam optimizer on images resized to $512 \times 512$. During inference, images are generated at a resolution of $1024 \times 576$ with 8 sampling steps. For the reconstruction process, we follow the setting of Street Gaussians \cite{yan2024street} and uniformly sample half of the images in each sequence as test frames and use the remaining for training. Sample iteration $T_s$ and final training iteration $T_e$ are set to 7,000 and 30,000. Sampling probability $p_\text{novel}$ for novel guidance is 0.4. 

\paragraph{Metrics.}
To evaluate the quality of scene reconstruction, the peak signal-to-noise ratio (PSNR) and Learned Perceptual Image Patch Similarity (LPIPS) \cite{zhang2018unreasonable} are used. To evaluate the quality of novel view generation, we use fr\'echet inception distance (FID) \cite{heusel2017gans}.

\begin{figure*}[!t]
\centering
	\includegraphics[width=0.986\textwidth]{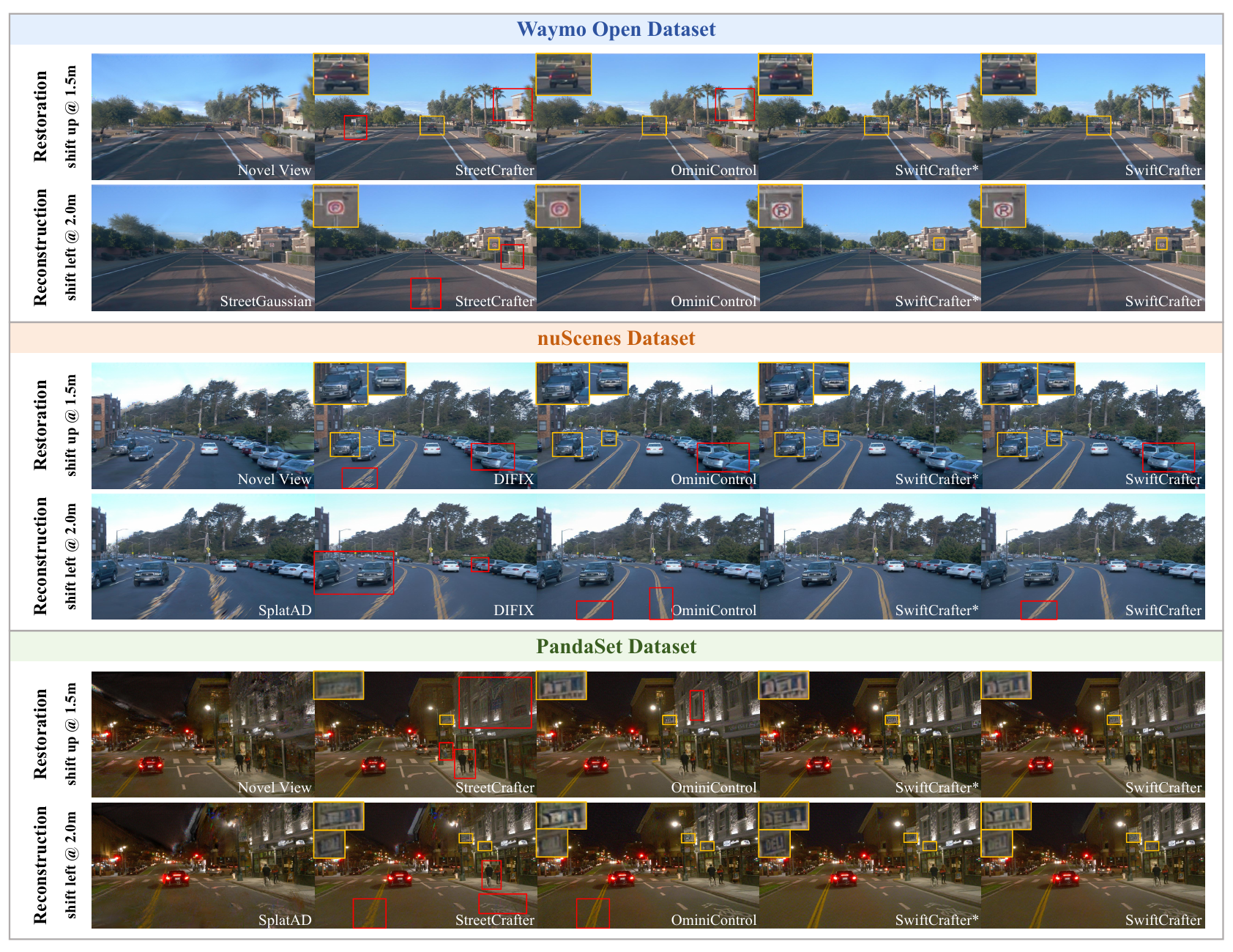} 
	\caption{Qualitative comparisons of artifact restoration and 3D scene reconstruction results on different benchmarks. We set $\alpha$ in the cost loss to 0.3 to approximate a 30\% sparsity level and SwiftCrafter* represents w/o. KV-cache.}
    \label{fig:main}
\end{figure*}

\subsection{Main Results}

\begin{table*}[!t]
\centering
\resizebox{1.0\linewidth}{!}{
\begin{tabular}{l|ccccc|ccccc|ccccc}
\toprule
\multirow{3}{*}{} & 
\multicolumn{5}{c|}{Waymo \cite{sun2020scalability}} & 
\multicolumn{5}{c|}{nuScenes \cite{caesar2020nuscenes}} & 
\multicolumn{5}{c}{PandaSet \cite{xiao2021pandaset}} \\ & 
\multicolumn{2}{c}{Interpolation} & 
\multicolumn{3}{c|}{Lane Shift @ FID$\downarrow$} & 
\multicolumn{2}{c}{Interpolation} & 
\multicolumn{3}{c|}{Lane Shift @ FID$\downarrow$} & 
\multicolumn{2}{c}{Interpolation} & 
\multicolumn{3}{c}{Lane Shift @ FID$\downarrow$} \\ 
\cmidrule(lr){2-3} \cmidrule(lr){4-6} \cmidrule(lr){7-8} \cmidrule(lr){9-11} \cmidrule(lr){12-13} \cmidrule(lr){14-16}  Methods
 & PSNR$\uparrow$ & LPIPS$\downarrow$ & s2m & s3m & u1.5m & PSNR$\uparrow$ & LPIPS$\downarrow$ & s2m & s3m & u1.5m & PSNR$\uparrow$ & LPIPS$\downarrow$ & s2m & s3m & u1.5m \\
 \midrule \midrule
EmerNeRF \cite{yang2024emernerf} & 26.09 & 0.199 & 90.17 & 109.14 & 87.73 & - & - & - & - & - & - & - & - & - & - \\
UniSim \cite{yang2023unisim} & - & - & - & - & - & - & - & - & - & - & 25.61 & 0.121 & 74.34 & 94.17 & 74.11 \\
NeuRAD \cite{tonderski2024neurad} & - & - & - & - & - & 27.24 & 0.109 & 73.62 & 95.40 & 70.31 & 27.19 & 0.106 & 63.45 & 87.42 & 61.51 \\
StreetGaussians \cite{yan2024street} & 30.82 & 0.146 & 73.96 & 94.68 & 71.43 & 27.56 & 0.157 & 77.84 & 96.32 & 73.73 & 27.40 & 0.117 & 69.84 & 89.31 & 66.73 \\
SplatAD \cite{hess2025splatad} & - & - & - & - & - & 28.02 & 0.099 & 69.25 & 87.62 & 68.83 & 27.51 & 0.103 & 67.82 & 87.42 & 65.01 \\
StreetCrafter \cite{yan2025streetcrafter} & 30.01 & 0.072 & 57.12 & 69.35 & 58.04 & 27.16 & 0.097 & 64.34 & 79.01 & 61.03 & 27.39 & 0.098 & 66.74 & 80.21 & 63.96 \\ 
DIFIX \cite{wu2025difix3d+} & 29.13 & 0.082 & 58.17 & 77.80 & 63.19 & 26.98 & 0.101 & 65.82 & 86.31 & 66.69 & - & - & - & - & - \\
LidarPainter \cite{ji2026lidarpainter} & 31.04 & 0.067 & 53.71 & 67.52 & 52.53 & 27.83 & \tbest{0.072} & 60.32 & 69.41 & 57.33 & 27.50 & \tbest{0.086} & 61.16 & 77.35 & 60.75 \\
UniControlNet$\dagger$ \cite{zhao2023uni} & 29.41 & 0.076 & 58.29 & 72.03 & 56.84 &27.49 & 0.086 & 64.29 & 76.35 & 63.11 & 27.38 & 0.101 & 64.52 & 77.61 & 64.17 \\
OminiControl$\dagger$ \cite{tan2025ominicontrol} & \sbest{32.42} & \tbest{0.063} & \tbest{49.16} & \sbest{61.48} & \sbest{45.52} & \sbest{29.30} & \sbest{0.066} & \sbest{56.12} & \sbest{63.49} & \best{52.47} & \sbest{29.23} & \best{0.076} & \tbest{58.49} & \best{69.91} & \sbest{57.26} \\
SwiftCrafter* (×0.3) & \best{32.64} & \best{0.060} & \best{48.25} & \best{61.25} & \best{45.22} & \best{29.71} & \best{0.064} & \best{54.72} & \best{62.93} & \sbest{53.61} & \best{29.39} & \best{0.076} & \best{57.35} & \sbest{70.32} & \best{56.74} \\ 
SwiftCrafter (×0.3) & \tbest{32.05} & \sbest{0.062} & \sbest{49.02} & \tbest{61.77} & \tbest{47.04} & \tbest{29.26} & \sbest{0.066} & \tbest{56.83} & \tbest{64.33} & \tbest{54.02} & \tbest{28.82} & \sbest{0.082} & \sbest{58.47} & \tbest{72.15} & \tbest{57.94} \\
\bottomrule
\end{tabular}
}
\caption{Quantitative comparison of SwiftCrafter with state-of-the-art methods on various street scence datasets. The \textbf{bold} and \underline{underlined} figures represent the optimal and sub-optimal results, respectively. $\dagger$ represents reproduction using the same settings with SwiftCrafter, s/u denote side/up shifts and * indicates w/o. KV-cache. We set $\alpha$ to 0.3 to approximate a 30\% sparsity level.} 
\label{tab:main}
\end{table*}

\paragraph{Quantitative Comparison.}
We report quantitative results of the trajectory interpolation (original trajectory) and extrapolation (lane shift, novel trajectory) in Table~\ref{tab:main}. We set $\alpha$ in cost loss to 0.3 to approximate a 30\% sparsity level.

In trajectory interpolation, although competing methods like StreetGaussians and SplatAD being trained exclusively on the original trajectory using ground truth views with roughly 10,000 more iterations, our approach achieves superior performance in both PSNR and LPIPS. This demonstrates that correct novel guidance will improve the reconstruction quality on the original trajectory by supplying additional multi-view constraints that help regularize and refine the underlying 3DGS representations, ultimately overcoming the limitations of single-trajectory supervision.

In trajectory extrapolation, we test the novel view quality on side (left and right) and up shifted cameras. Novel guidance is important in reducing artifacts and restore corruptions, thus methods trained exclusively on original trajectory degrades significantly. Meanwhile, SwiftCrafter generates more consistent novel supervision than exiting methods (e.g., StreetCrafter, LidarPainter), achieving the lowest FID.

\paragraph{Qualitative Comparison.}
Qualitative results for novel view synthesis and 3D scene reconstruction are presented in Figure~\ref{fig:main}. We still use a sparsity of 30\% as above.

For the task of generating novel view guidance with artifact rendering, existing diffusion methods such as StreetCrafter and OminiControl frequently destroy text regions and signs. Beyond, StreetCrafter tends to generate corrupted vehicles, whereas DIFIX fails to restore deformed lane lines even when referenced against ground truth views. In contrast, our method successfully removes artifacts, repairs lane lines, and preserves fine details.

For the task of 3D scene reconstruction, StreetGaussians trained solely on the original trajectory suffers from a lack of supervision, leading to highly deformed lane lines. Furthermore, while post-processing approaches such as StreetCrafter and DIFIX attempt to assist, they still fail in text regions, produce secondary artifacts on vehicles and buildings, and introduce transparent structural flaws. Conversely, our method delivers the smoothest and most reliable reconstruction results on novel trajectories.

\begin{table}
\centering
\resizebox{\columnwidth}{!}{
\begin{tabular}{lccccccc}
\toprule
\multirow{2}{*}{Methods} & \multicolumn{2}{c}{Interpolation} & \multicolumn{3}{c}{Lane Shift @ FID} & \multicolumn{2}{c}{Efficiency} \\ 
\cmidrule(lr){2-3} \cmidrule(lr){4-6} \cmidrule(lr){7-8}
 & PSNR & LPIPS & s2m & s3m & u1.5m & FLOPs & Time \\
 \midrule
StreetCrafter & 30.01 & 0.072 & 57.12 & 69.35 & 58.04 & \sbest{3.06} & 6.27 \\ 
DIFIX & 29.13 & 0.082 & 58.17 & 77.80 & 63.19 & \best{2.15} & \best{1.04} \\
UniControlNet & 29.41 & 0.076 & 58.29 & 72.03 & 56.84 & 26.46 & 5.17 \\
OminiControl & \tbest{32.42} & 0.063 & 49.16 & \sbest{61.48} & \sbest{45.52} & 67.32 & 13.46 \\
Ours (×1.0) & 32.08 & \sbest{0.061} & 48.92 & 61.62 & 46.74 & 18.59 & 5.09 \\
Ours (×0.9) & 32.22 & 0.063 & 48.80 & 61.72 & 46.44 & 15.60 & 4.48 \\
Ours (×0.7) & \tbest{32.42} & \sbest{0.061} & \sbest{48.59} & 61.64 & 46.23 & 12.75 & 3.59 \\
Ours (×0.5) & \sbest{32.46} & \tbest{0.062} & \tbest{48.68} & \tbest{61.49} & \tbest{45.98} & 9.97 & \tbest{2.96} \\
Ours (×0.3) & 32.05 & \tbest{0.062} & 49.02 & 61.77 & 47.04 & \tbest{6.83} & \sbest{1.94} \\
Ours* (×0.3) & \best{32.64} & \best{0.060} & \best{48.25} & \best{61.25} & \best{45.22} & 12.78 & 3.31 \\ 
\bottomrule
\end{tabular}
}
\caption{Quantitative ablation of sparsity level on Waymo Open Dataset. ``FLOPs (T)$\downarrow$" is the floating-point operations and ``Time (s)$\downarrow$" is the time consumed per frame.}
\label{tab:sparsity}
\end{table}

\begin{figure}[!t]
    \centering
    \makebox[1\linewidth][c]{
    \includegraphics[width=1\linewidth]{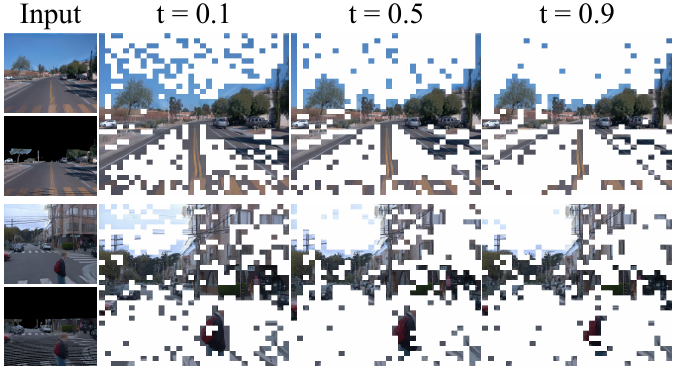}} 
    \caption{Visualized examples of the token activation process at different denoising steps.
    }
    \label{fig:prune}
\end{figure}

\subsection{Ablation Studies}

\paragraph{Dynamic Sparsification for Model Scaling.} Our SwiftCrafter enables flexible and efficient model scaling. As shown in Table~\ref{tab:sparsity} and Figure~\ref{fig:sparsity} (in Appendix C), by adjusting the sparsity ratio (from ×1.0 down to ×0.3), SwiftCrafter substantially reduces FLOPs and per-frame inference latency. Crucially, aggressive sparsity configurations (e.g., $\alpha$ = 0.3, 0.5) maintain, and in certain metrics even optimize reconstruction and generation fidelity compared to dense computation, confirming that skipping temporarily converged tokens eliminates redundancy without degrading visual quality. Moreover, SwiftCrafter uses only 29M trainable parameters, matching OminiControl and far fewer than StreetCrafter (969M), DIFIX (867M), and UniControlNet (3,302M).

Furthermore, we analyze the token activation dynamics in Figure~\ref{fig:prune}. At early timesteps, most tokens are activated to capture the global image structure. As denoising progresses, converged tokens are skipped, leaving only those in regions with severe artifacts or complex structures active for further refinement. This observation motivates our adaptive computation strategy, which focuses computation on tokens requiring substantial updates.

\paragraph{Impact of Modal-Decoupled Attention.} As provided in Table~\ref{tab:MDA} and Figure~\ref{fig:MDA} (in Appendix C), incorporating MDA consistently outperforms the variant without MDA. This underscores the necessity of modal decoupling: allowing LiDAR tokens to absorb artifact information would corrupt the intrinsic spatial geometric knowledge they encode. In addition, with effective decoupling, the LiDAR features to exhibit minimal variation across denoising steps. This temporal stability mitigates the degradation introduced by KV-cache. 

\begin{table}
\centering
\resizebox{\columnwidth}{!}{
\begin{tabular}{lcccccc}
\toprule
\multirow{2}{*}{Methods} & \multicolumn{2}{c}{Interpolation} & \multicolumn{3}{c}{Lane Shift @ FID} & \multirow{2}{*}{AttnOps} \\ 
\cmidrule(lr){2-3} \cmidrule(lr){4-6} 
 & PSNR & LPIPS & s2m & s3m & u1.5m \\
 \midrule
w/o. MDA & \sbest{32.53} & \sbest{0.063} & \sbest{48.34} & \sbest{61.44} & \sbest{45.29} & 7.44 \\
\quad + KV-cache & 31.65 & 0.064 & 50.12 & 63.34 & 48.59 & \best{3.72} \\ 
w. MDA & \best{32.68} & \best{0.061} & \best{48.32} & \best{61.18} & \best{45.10} & \sbest{5.58} \\
\quad + KV-cache & 32.08 & \best{0.061} & 48.92 & 61.52 & 46.74 & \best{3.72} \\
\bottomrule
\end{tabular}
}
\caption{Quantitative ablation of modal-decoupled attention on Waymo Open Dataset. ``AttnOps (T)$\downarrow$'' is short for attention operations. Token routing mechanism is not used.} 
\label{tab:MDA}
\end{table}

\paragraph{Different Options for Trainable LoRA.} As demonstrated in Table~\ref{tab:lora} and Figure~\ref{fig:lora} (in Appendix C), evaluating different LoRA strategies reveals that Union LoRA struggles to balance the competing objectives of artifact restoration and geometric guidance under a shared parameter space. Applying them individually exposes complementary limitations: Denoise LoRA alone excels at cleaning artifacts but lacks robust geometry, whereas LiDAR LoRA alone preserves spatial layout yet falls short in fine-grained text and artifact recovery. Combining both dedicated adaptations allows each branch to fulfill its specialized role without interference, jointly achieving superior performance.

\begin{table}
\centering
\resizebox{\columnwidth}{!}{
\begin{tabular}{lcccccc}
\toprule
\multirow{2}{*}{Methods} & \multicolumn{2}{c}{Interpolation} & \multicolumn{3}{c}{Lane Shift @ FID} \\ 
\cmidrule(lr){2-3} \cmidrule(lr){4-6} 
 & PSNR & LPIPS & s2m & s3m & u1.5m \\
 \midrule
w. Union LoRA & \sbest{31.86} & \sbest{0.063} & \sbest{49.86} & \sbest{62.47} & \sbest{48.24} \\
w. Denoise LoRA & 31.72 & \sbest{0.063} & 50.04 & 63.19 & 48.56 \\
w. LiDAR LoRA & 31.64 & 0.064 & 50.21 & 63.01 & 48.78 \\ 
w. Denoise + LiDAR LoRA & \best{32.08} & \best{0.061} & \best{48.92} & \best{61.52} & \best{46.74} \\
\bottomrule
\end{tabular}
}
\caption{Quantitative ablation of LoRA setting on Waymo Open Dataset. Token routing mechanism is not used.}
\label{tab:lora}
\end{table}

\section{Conclusion}
We introduced SwiftCrafter, a convergence-aware diffusion framework that enables efficient LiDAR-guided novel view synthesis for driving scene reconstruction. Instead of performing uniform dense denoising, SwiftCrafter employs a lightweight router to adaptively skip temporarily converged tokens, reducing redundant computation while maintaining high-quality generation. Furthermore, the proposed modal-decoupled attention effectively incorporates pixel-aligned LiDAR geometry into the denoising process, improving structural consistency under sparse computation. Extensive experiments on multiple autonomous driving benchmarks demonstrate that SwiftCrafter achieves a favorable trade-off between efficiency and reconstruction quality, highlighting the potential of convergence-aware computation as an efficient paradigm for diffusion-based scene generation and autonomous driving applications.

\section*{Acknowledgments}

The authors would like to thank the Department of Computer Science and Warwick Manufacturing Group (WMG) at the University of Warwick for its support. This work was supported 
by the National Natural Science Foundation of China (No. 62606373) 
and the Department of Science and Technology of Hubei Province 
(No. 2026DJA002).

\bibliography{aaai2027}

@article{kerbl20233d,
  title={3d gaussian splatting for real-time radiance field rendering.},
  author={Kerbl, Bernhard and Kopanas, Georgios and Leimk{\"u}hler, Thomas and Drettakis, George and others},
  journal={ACM Trans. Graph.},
  volume={42},
  number={4},
  pages={139--1},
  year={2023}
}

@inproceedings{yan2024street,
  title={Street gaussians: Modeling dynamic urban scenes with gaussian splatting},
  author={Yan, Yunzhi and Lin, Haotong and Zhou, Chenxu and Wang, Weijie and Sun, Haiyang and Zhan, Kun and Lang, Xianpeng and Zhou, Xiaowei and Peng, Sida},
  booktitle={European Conference on Computer Vision},
  pages={156--173},
  year={2024},
  organization={Springer}
}

@inproceedings{yang2024emernerf,
  title={Emernerf: Emergent spatial-temporal scene decomposition via self-supervision},
  author={Yang, Jiawei and Ivanovic, Boris and Litany, Or and Weng, Xinshuo and Kim, Seung Wook and Li, Boyi and Che, Tong and Xu, Danfei and Fidler, Sanja and Pavone, Marco and others},
  booktitle={International Conference on Learning Representations},
  volume={2024},
  pages={16739--16766},
  year={2024}
}

@inproceedings{yan2025streetcrafter,
  title={Streetcrafter: Street view synthesis with controllable video diffusion models},
  author={Yan, Yunzhi and Xu, Zhen and Lin, Haotong and Jin, Haian and Guo, Haoyu and Wang, Yida and Zhan, Kun and Lang, Xianpeng and Bao, Hujun and Zhou, Xiaowei and others},
  booktitle={Proceedings of the Computer Vision and Pattern Recognition Conference},
  pages={822--832},
  year={2025}
}

@inproceedings{wu2025difix3d+,
  title={Difix3d+: Improving 3d reconstructions with single-step diffusion models},
  author={Wu, Jay Zhangjie and Zhang, Yuxuan and Turki, Haithem and Ren, Xuanchi and Gao, Jun and Shou, Mike Zheng and Fidler, Sanja and Gojcic, Zan and Ling, Huan},
  booktitle={Proceedings of the IEEE/CVF Conference on Computer Vision and Pattern Recognition},
  pages={26024--26035},
  year={2025}
}

@article{mildenhall2021nerf,
  title={Nerf: Representing scenes as neural radiance fields for view synthesis},
  author={Mildenhall, Ben and Srinivasan, Pratul P and Tancik, Matthew and Barron, Jonathan T and Ramamoorthi, Ravi and Ng, Ren},
  journal={Communications of the ACM},
  volume={65},
  number={1},
  pages={99--106},
  year={2021},
  publisher={ACM New York, NY, USA}
}

@inproceedings{tonderski2024neurad,
  title={Neurad: Neural rendering for autonomous driving},
  author={Tonderski, Adam and Lindstr{\"o}m, Carl and Hess, Georg and Ljungbergh, William and Svensson, Lennart and Petersson, Christoffer},
  booktitle={Proceedings of the IEEE/CVF Conference on Computer Vision and Pattern Recognition},
  pages={14895--14904},
  year={2024}
}

@inproceedings{hess2025splatad,
  title={Splatad: Real-time lidar and camera rendering with 3d gaussian splatting for autonomous driving},
  author={Hess, Georg and Lindstr{\"o}m, Carl and Fatemi, Maryam and Petersson, Christoffer and Svensson, Lennart},
  booktitle={Proceedings of the Computer Vision and Pattern Recognition Conference},
  pages={11982--11992},
  year={2025}
}

@inproceedings{zhao2025drivedreamer4d,
  title={Drivedreamer4d: World models are effective data machines for 4d driving scene representation},
  author={Zhao, Guosheng and Ni, Chaojun and Wang, Xiaofeng and Zhu, Zheng and Zhang, Xueyang and Wang, Yida and Huang, Guan and Chen, Xinze and Wang, Boyuan and Zhang, Youyi and others},
  booktitle={Proceedings of the computer vision and pattern recognition conference},
  pages={12015--12026},
  year={2025}
}

@inproceedings{ni2025recondreamer,
  title={Recondreamer: Crafting world models for driving scene reconstruction via online restoration},
  author={Ni, Chaojun and Zhao, Guosheng and Wang, Xiaofeng and Zhu, Zheng and Qin, Wenkang and Huang, Guan and Liu, Chen and Chen, Yuyin and Wang, Yida and Zhang, Xueyang and others},
  booktitle={Proceedings of the Computer Vision and Pattern Recognition Conference},
  pages={1559--1569},
  year={2025}
}

@inproceedings{ji2026lidarpainter,
  title={LidarPainter: One-Step Away from Any Lidar View to Novel Guidance},
  author={Ji, Yuzhou and Ma, Ke and Cai, Hong and Zhang, Anchun and Ma, Lizhuang and Tan, Xin},
  booktitle={Proceedings of the AAAI Conference on Artificial Intelligence},
  volume={40},
  pages={5332--5340},
  year={2026}
}

@article{liu2022flow,
  title={Flow straight and fast: Learning to generate and transfer data with rectified flow},
  author={Liu, Xingchao and Gong, Chengyue and Liu, Qiang},
  journal={arXiv preprint arXiv:2209.03003},
  year={2022}
}

@article{lipman2022flow,
  title={Flow matching for generative modeling},
  author={Lipman, Yaron and Chen, Ricky TQ and Ben-Hamu, Heli and Nickel, Maximilian and Le, Matt},
  journal={arXiv preprint arXiv:2210.02747},
  year={2022}
}

@misc{flux,
  author={Black Forest Labs},
  title={FLUX: Official Inference Repository for FLUX.1 Models},
  year=2024,
  url={https://github.com/black-forest-labs/flux},
  note={Accessed: 2024-11-12}
}

@inproceedings{caesar2020nuscenes,
  title={nuscenes: A multimodal dataset for autonomous driving},
  author={Caesar, Holger and Bankiti, Varun and Lang, Alex H and Vora, Sourabh and Liong, Venice Erin and Xu, Qiang and Krishnan, Anush and Pan, Yu and Baldan, Giancarlo and Beijbom, Oscar},
  booktitle={Proceedings of the IEEE/CVF conference on computer vision and pattern recognition},
  pages={11621--11631},
  year={2020}
}

@inproceedings{sun2020scalability,
  title={Scalability in perception for autonomous driving: Waymo open dataset},
  author={Sun, Pei and Kretzschmar, Henrik and Dotiwalla, Xerxes and Chouard, Aurelien and Patnaik, Vijaysai and Tsui, Paul and Guo, James and Zhou, Yin and Chai, Yuning and Caine, Benjamin and others},
  booktitle={Proceedings of the IEEE/CVF conference on computer vision and pattern recognition},
  pages={2446--2454},
  year={2020}
}

@inproceedings{xiao2021pandaset,
  title={Pandaset: Advanced sensor suite dataset for autonomous driving},
  author={Xiao, Pengchuan and Shao, Zhenlei and Hao, Steven and Zhang, Zishuo and Chai, Xiaolin and Jiao, Judy and Li, Zesong and Wu, Jian and Sun, Kai and Jiang, Kun and others},
  booktitle={2021 IEEE international intelligent transportation systems conference (ITSC)},
  pages={3095--3101},
  year={2021},
  organization={IEEE}
}

@inproceedings{zhang2018unreasonable,
  title={The unreasonable effectiveness of deep features as a perceptual metric},
  author={Zhang, Richard and Isola, Phillip and Efros, Alexei A and Shechtman, Eli and Wang, Oliver},
  booktitle={Proceedings of the IEEE conference on computer vision and pattern recognition},
  pages={586--595},
  year={2018}
}

@article{heusel2017gans,
  title={Gans trained by a two time-scale update rule converge to a local nash equilibrium},
  author={Heusel, Martin and Ramsauer, Hubert and Unterthiner, Thomas and Nessler, Bernhard and Hochreiter, Sepp},
  journal={Advances in neural information processing systems},
  volume={30},
  year={2017}
}

@inproceedings{tan2025ominicontrol,
  title={Ominicontrol: Minimal and universal control for diffusion transformer},
  author={Tan, Zhenxiong and Liu, Songhua and Yang, Xingyi and Xue, Qiaochu and Wang, Xinchao},
  booktitle={Proceedings of the IEEE/CVF International Conference on Computer Vision},
  pages={14940--14950},
  year={2025}
}

@inproceedings{sohl2015deep,
  title={Deep unsupervised learning using nonequilibrium thermodynamics},
  author={Sohl-Dickstein, Jascha and Weiss, Eric and Maheswaranathan, Niru and Ganguli, Surya},
  booktitle={International conference on machine learning},
  pages={2256--2265},
  year={2015},
  organization={PMLR}
}

@article{goodfellow2020generative,
  title={Generative adversarial networks},
  author={Goodfellow, Ian and Pouget-Abadie, Jean and Mirza, Mehdi and Xu, Bing and Warde-Farley, David and Ozair, Sherjil and Courville, Aaron and Bengio, Yoshua},
  journal={Communications of the ACM},
  volume={63},
  number={11},
  pages={139--144},
  year={2020},
  publisher={ACM New York, NY, USA}
}

@article{ho2020denoising,
  title={Denoising diffusion probabilistic models},
  author={Ho, Jonathan and Jain, Ajay and Abbeel, Pieter},
  journal={Advances in neural information processing systems},
  volume={33},
  pages={6840--6851},
  year={2020}
}

@inproceedings{rombach2022high,
  title={High-resolution image synthesis with latent diffusion models},
  author={Rombach, Robin and Blattmann, Andreas and Lorenz, Dominik and Esser, Patrick and Ommer, Bj{\"o}rn},
  booktitle={Proceedings of the IEEE/CVF conference on computer vision and pattern recognition},
  pages={10684--10695},
  year={2022}
}

@inproceedings{SD3,
  title={Scaling rectified flow transformers for high-resolution image synthesis},
  author={Esser, Patrick and Kulal, Sumith and Blattmann, Andreas and Entezari, Rahim and M{\"u}ller, Jonas and Saini, Harry and Levi, Yam and Lorenz, Dominik and Sauer, Axel and Boesel, Frederic and others},
  booktitle={Forty-first international conference on machine learning},
  year={2024}
}

@inproceedings{liu2023instaflow,
  title={Instaflow: One step is enough for high-quality diffusion-based text-to-image generation},
  author={Liu, Xingchao and Zhang, Xiwen and Ma, Jianzhu and Peng, Jian and others},
  booktitle={The Twelfth International Conference on Learning Representations},
  year={2023}
}

@inproceedings{kwak2024vivid,
  title={Vivid-1-to-3: Novel view synthesis with video diffusion models},
  author={Kwak, Jeong-gi and Dong, Erqun and Jin, Yuhe and Ko, Hanseok and Mahajan, Shweta and Yi, Kwang Moo},
  booktitle={Proceedings of the IEEE/CVF Conference on Computer Vision and Pattern Recognition},
  pages={6775--6785},
  year={2024}
}

@article{hu2022lora,
  title={Lora: Low-rank adaptation of large language models.},
  author={Hu, Edward J and Shen, Yelong and Wallis, Phillip and Allen-Zhu, Zeyuan and Li, Yuanzhi and Wang, Shean and Wang, Liang and Chen, Weizhu and others},
  journal={Iclr},
  volume={1},
  number={2},
  pages={3},
  year={2022}
}

@inproceedings{yang2023unisim,
  title={Unisim: A neural closed-loop sensor simulator},
  author={Yang, Ze and Chen, Yun and Wang, Jingkang and Manivasagam, Sivabalan and Ma, Wei-Chiu and Yang, Anqi Joyce and Urtasun, Raquel},
  booktitle={Proceedings of the IEEE/CVF Conference on Computer Vision and Pattern Recognition},
  pages={1389--1399},
  year={2023}
}

@article{zhao2023uni,
  title={Uni-controlnet: All-in-one control to text-to-image diffusion models},
  author={Zhao, Shihao and Chen, Dongdong and Chen, Yen-Chun and Bao, Jianmin and Hao, Shaozhe and Yuan, Lu and Wong, Kwan-Yee K},
  journal={Advances in neural information processing systems},
  volume={36},
  pages={11127--11150},
  year={2023}
}

@inproceedings{fang2025flexcontrol,
  title={FlexControl: Computation-Aware Conditional Control with Differentiable Router for Text-to-Image Generation},
  author={Fang, Zheng and Xiang, Lichuan and Cai, Xu and Zhou, Kaicheng and Wen, Hongkai},
  booktitle={Forty-second International Conference on Machine Learning},
  year={2025}
}

@inproceedings{fang2026dynfusion,
  title={DynFusion: Rethinking Condition Fusion for Adaptive Multi-condition Text-to-Image Generation},
  author={Fang, Zheng and Xiang, Lichuan and Cai, Xu and Wang, Bing and Yang, Bo and Wen, Hongkai},
  booktitle={Conference on Computer Vision and Pattern Recognition},
  year={2026}
}

@article{fang2025low,
  title={A low functional redundancy-based network slimming method for accelerating deep neural networks},
  author={Fang, Zheng and Yin, Bo},
  journal={Alexandria Engineering Journal},
  volume={119},
  pages={437--450},
  year={2025},
  publisher={Elsevier}
}

@article{wang2026embedding,
  title={Embedding Foundation Model Predictions in Discrete-Choice Models with Structural Guarantees},
  author={Wang, Yingshuo and Sun, Xian and Li, Yanhang and Fan, Zhichao and Zhuang, Zexin},
  journal={arXiv preprint arXiv:2606.26432},
  year={2026}
}

@article{li2026sdflow,
  title={SDFlow: Similarity-Driven Flow Matching for Time Series Generation},
  author={Li, Wei and Feng, Shibo and Wu, Pengcheng and Gao, Xingyu and Wu, Min and Zhao, Peilin},
  journal={arXiv preprint arXiv:2605.05736},
  year={2026}
}

@article{gu2026principal,
  title={Principal-timestep Restricted Init via Sparse Matrix-decomposition in Flow-matching},
  author={Gu, Jiayang and Fang, Zheng and Xiang, Lichaun and Liu, Fanghui and Cai, Xu and Wen, Hongkai},
  journal={arXiv preprint arXiv:2609.15643},
  year={2026}
}

@inproceedings{li2026semanticvla,
  title={Semanticvla: Semantic-aligned sparsification and enhancement for efficient robotic manipulation},
  author={Li, Wei and Zhang, Renshan and Shao, Rui and Fang, Zhijian and Zhou, Kaiwen and Tian, Zhuotao and Nie, Liqiang},
  booktitle={Proceedings of the AAAI Conference on Artificial Intelligence},
  volume={40},
  pages={18397--18405},
  year={2026}
}

@inproceedings{li2025lion,
  title={Lion-fs: Fast \& slow video-language thinker as online video assistant},
  author={Li, Wei and Hu, Bing and Shao, Rui and Shen, Leyang and Nie, Liqiang},
  booktitle={2025 IEEE/CVF Conference on Computer Vision and Pattern Recognition (CVPR)},
  pages={3240--3251},
  year={2025},
  organization={IEEE}
}

@article{li2026consisvla,
  title={Consisvla-4d: Advancing spatiotemporal consistency in efficient 3d-perception and 4d-reasoning for robotic manipulation},
  author={Li, Wei and Liu, Jizhihui and Yixing, Li and Tong, Junwen and Shao, Rui and Nie, Liqiang},
  journal={arXiv preprint arXiv:2605.05126},
  year={2026}
}

@article{li2026unimpa,
  title={UniMPA: A unified memory-prediction-action model via action-grounded transition modeling},
  author={Li, Wei and Shao, Rui and He, Jie and Zhang, Lingsen and Liu, Ziwei and Nie, Liqiang},
  journal={arXiv preprint arXiv:2609.11875},
  year={2026}
}

@article{fang2022fast,
  title={Fast environmental sound classification based on resource adaptive convolutional neural network},
  author={Fang, Zheng and Yin, Bo and Du, Zehua and Huang, Xianqing},
  journal={Scientific Reports},
  volume={12},
  number={1},
  pages={6599},
  year={2022},
  publisher={Nature Publishing Group UK, London}
}

@inproceedings{chen2026d3,
  title={D3-Subsidy: Online and Sequential Driver Subsidy Decision-Making for Large-Scale Ride-Hailing Market},
  author={Chen, Taijie and Su, Rui and Feng, Siyuan and Zhang, Laoming and Zhang, Hongyang and Wang, Haijiao and Ma, Zhaofeng and Ke, Jintao and Ma, Li},
  booktitle={Proceedings of the 32nd ACM SIGKDD Conference on Knowledge Discovery and Data Mining V. 2},
  pages={7094--7105},
  year={2026}
}

@article{huang2026warpgan,
  title={WarpGAN: Warping-Guided 3D GAN Inversion with Style-Based Novel View Inpainting},
  author={Huang, Kaitao and Yan, Yan and Xue, Jing-Hao and Wang, Hanzi},
  journal={Advances in Neural Information Processing Systems},
  volume={38},
  pages={159588--159612},
  year={2026}
}

\cleardoublepage
\appendix

We provide comprehensive supplementary material to support the methodology, implementation, and analysis introduced in the main paper on SwiftCrafter. 

\section{A Preliminaries}

\subsection{A.1 Flow Matching.} Flow matching \cite{liu2022flow, lipman2022flow, li2026sdflow} learns a continuous-time velocity field that transports samples between a noise distribution $p_0$ and a data distribution $p_1$. Given a noise sample $\bm{z}_0 \sim \mathcal{N}(0,1)$ and a data sample $\bm{z}_1 \sim p_{\text{data}}$, the interpolation path is defined as:
\begin{equation}
\bm{z}_t=(1-t)\bm{z}_0 + t\bm{z}_t, \quad t\in[0,1].
\end{equation}
The time derivative of this path yields the target velocity:
\begin{equation}
v^*=\frac{d\bm{z}_t}{dt}=\bm{z}_1-\bm{z}_0.
\end{equation}
A neural network $v_\theta$ is trained to predict this velocity field by minimizing the conditional flow matching objective:
\begin{equation}
\mathcal{L}_\text{CFM}=\mathbb{E}_{t \sim \mathcal{U}(0,1), \bm{z}_0, \bm{z}_1}\left [ \left \| v_\theta (\bm{z}_t,t)-(\bm{z}_1-\bm{z}_0) \right \|^2  \right ].
\end{equation}
At inference time, starting from a noise sample $\bm{z}_0$, the clean sample is obtained by integrating the learned velocity field using an ODE solver. In practice, Euler discretization with $T$ steps is commonly adopted:
\begin{equation}
\bm{z}_{t+\Delta t}=\bm{z}_t+\Delta t \cdot v_\theta(\bm{z}_t,t).
\end{equation}

\subsection{A.2 3D Gaussian Splatting.} 3DGS \cite{kerbl20233d} represents a scene as a collection of learnable Gaussian primitives. Each primitive $\mathcal{G}$ carries a set of optimizable attributes: center position $\bm{\mu} \in \mathbb{R}^3$, rotation quaternion $\bm{r} \in \mathbb{R}^4$, and scaling vector $\bm{s} \in \mathbb{R}^3_+$ that jointly define the spatial extent, per-point opacity $o \in [0,1]$, and spherical harmonics (SH) coefficients $\bm{z} \in \mathbb{R}^k$ encoding view-dependent appearance. The spatial influence of each primitive follows:
\begin{equation}
\mathcal{G}(\bm{x})=\text{exp}\Big ( -\frac{1}{2}(\bm{x}-\bm{\mu})^\top \bm{\Sigma}^{-1}(\bm{x}-\bm{\mu}) \Big ).
\end{equation}
The covariance $\bm{\Sigma}$ is factorized as $\bm{\Sigma}=\bm{R}\bm{S}\bm{S}^{\top}\bm{R}^{\top}$ to guarantee positive semi-definiteness, where $\bm{R}$ and $\bm{S}$ are the rotation and diagonal scaling matrices derived from $\bm{r}$ and $\bm{s}$ respectively. To render a given viewpoint, each 3D Gaussian is splatted onto screen space via the local affine approximation of the camera projection:
\begin{equation}
\bm{\Sigma}^*=\mathbf{J}\mathbf{W} \bm{\Sigma} \mathbf{W}^{\top}\mathbf{J}^{\top},
\end{equation}
where $\mathbf{W}$ denotes the camera extrinsic and $\mathbf{J}$ the Jacobian of the perspective mapping evaluated at the primitive center.

\section{B Implementation details}

\subsection{B.1 Datasets}
We conduct experiments on Waymo Open Dataset \cite{sun2020scalability}, nuScenes \cite{caesar2020nuscenes} and PandaSet \cite{xiao2021pandaset} datasets. The proposed SwiftCrafter is trained on 100 sequences of Waymo and nuScenes including 5,000 frames. To evaluate the novel view synthesis ability, we select 15 sequences from Waymo, 5 sequences from PandaSet, and 10 sequences from
nuScenes as test set.

\subsection{B.2 Setup}
We initialize our SwiftCrafter from the pretrained checkpoint of FLUX.1-schnell \cite{flux}. We adopt Adam optimizer with a learning rate of $1e^{-5}$ and batch size of 16. The rank of LoRAs is uniformly set to 4. We first finetune the SwiftCrafter for 10,000 steps with all tokens activated to avoid cold boot, and then finetune with the router for 40,000 steps. The model is trained on 8 NVIDIA A100 GPUs with resolution of $512 \times 512$. During inference, the generated size is set to $1024 \times 576$, and 8 sampling steps are used. 

When conducting the training and evaluation on OminiControl and ControlNet-Union, we consider artifact image and LiDAR image as condition input, and share the same backbone initialization and hyperparameter settings with us.

For the reconstruction process, we follow the setting of Street Gaussians \cite{yan2024street}. For original  trajectory, we uniformly sample half of the images in each sequence as test frames and use the remaining for training. We test SwiftCrafter with single round of novel sample. For the diffusion prior distillation process from SwiftCrafer to 3DGS, sample iteration $T_s$ and final training iteration $T_e$ are set to 7,000 and 30,000. Sampling probability $p_\text{novel}$ for novel guidance is 0.4. The same $\lambda_\text{novel}$ in reconstruction loss and $p_\text{novel}$ are used for all diffusion-based scene reconstruction methods in our experiment, and others follow their original settings (except OminiControl and ControlNet-Union, which are consistent with us). Among them, we provide DIFIX with ground-truth training views as reference images, and use the same artifact and LiDAR rendering as input for other methods. The training and evaluation are conducted on one NVIDIA A100 GPU.

\subsection{B.3 Metrics}
To evaluate the quality of scene reconstruction, the peak signal-to-noise ratio (PSNR) and Learned Perceptual Image Patch Similarity (LPIPS) \cite{zhang2018unreasonable} are used. To evaluate the quality of novel view generation, we use fr\'echet inception distance (FID) \cite{heusel2017gans} due to the lack of ground-truth for novel views.

\section{C More Experimental Results}

More qualitative ablation results on novel view synthesis are provided here. 

\begin{figure*}[!t]
\centering
	\includegraphics[width=1.0\textwidth]{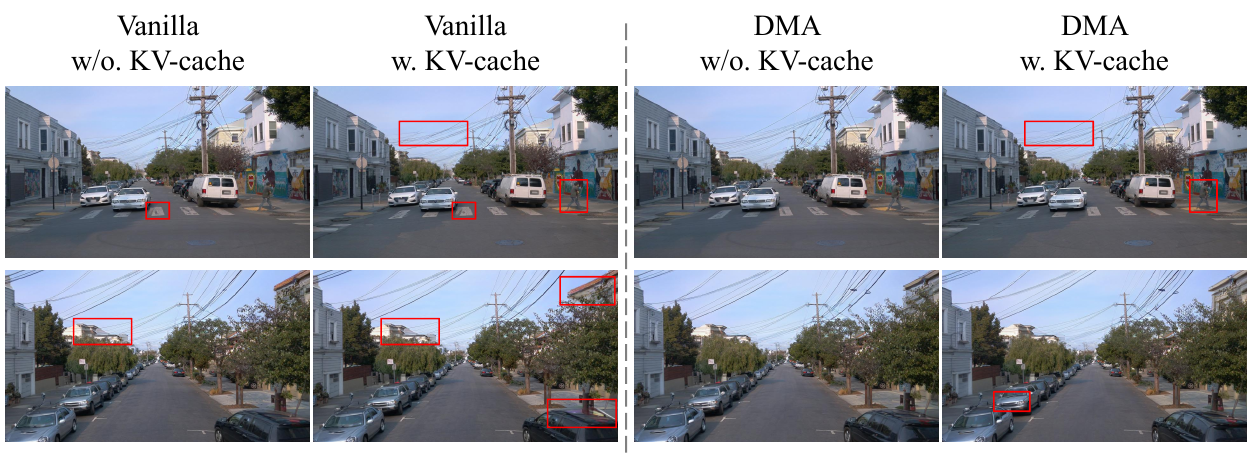} 
	\caption{Qualitative ablation of modal-decoupled attention on novel view synthesis. Token routing mechanism is not used to avoid unfair comparison due to inconsistent token activation under different settings.}
    \label{fig:MDA}
\end{figure*}

The visualization results in Figure~\ref{fig:MDA} demonstrate that SwiftCrafter performs better with our proposed modal-decoupled attention. 

\begin{figure*}[!t]
\centering
	\includegraphics[width=1.0\textwidth]{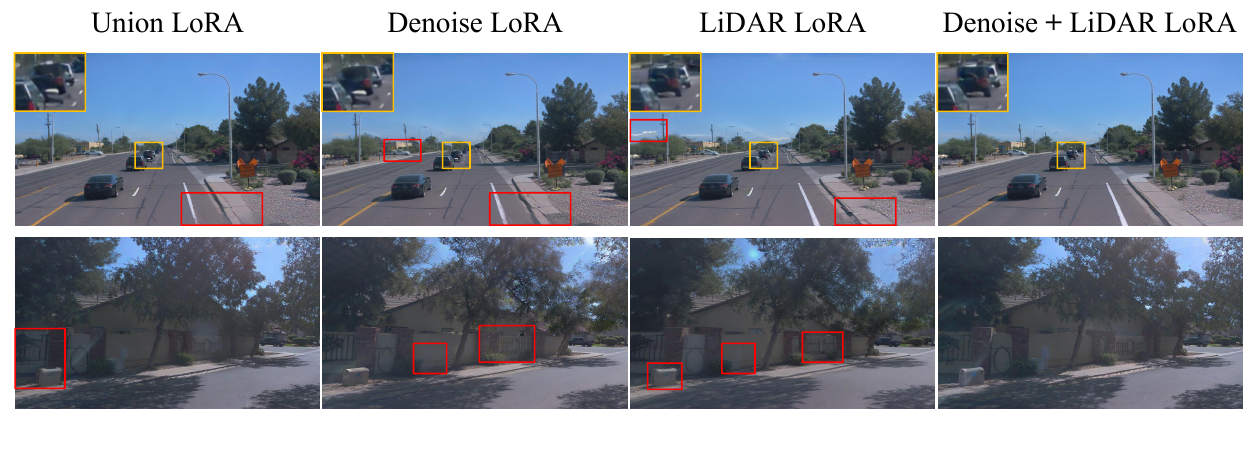} 
	\caption{Qualitative ablation of LoRA setting on novel view synthesis. Token routing mechanism is not used to avoid unfair comparison due to inconsistent token activation under different settings.}
    \label{fig:lora}
\end{figure*}

The qualitative results in Figure~\ref{fig:lora} demonstrate that the model must simultaneously learn the mapping from artifact latent representations to clean ones while effectively extracting LiDAR features during fine-tuning. More importantly, functionally decoupling both enables more effective artifact restoration and leads to higher-quality generation.

\begin{figure*}[!t]
\centering
	\includegraphics[width=1.0\textwidth]{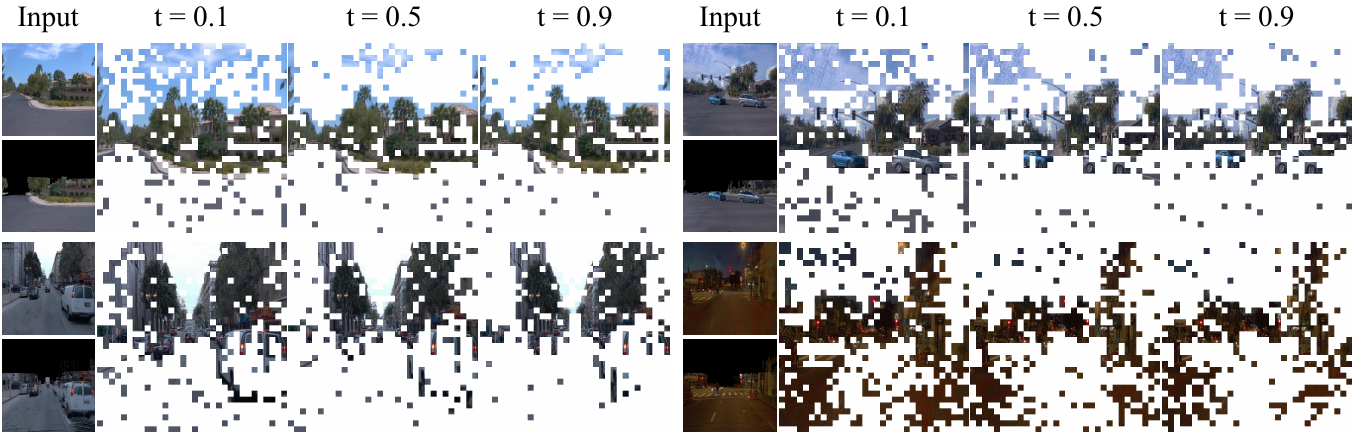} 
	\caption{More visualization examples of the token activation process at different denoising steps. The left part is input artifact image and LiDAR image. The right part is token activation dynamics at timestep t = 0.9, 0.5, 0.1, respectively. The masked regions represent not be activated at current timestep.}
    \label{fig:dynamic2}
\end{figure*}

Figure~\ref{fig:dynamic2} further illustrates the token activation dynamics. Tokens with mild artifacts or simple structures require less computation, while those with severe artifacts or complex details demand more refined denoising. This adaptive computation enables SwiftCrafter to achieve a better trade-off between efficiency and reconstruction quality. 

\begin{figure*}[!t]
\centering
	\includegraphics[width=1.0\textwidth]{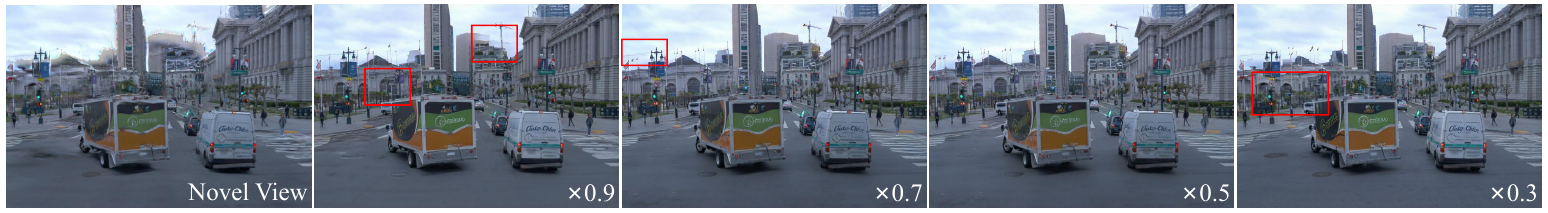} 
	\caption{Qualitative ablation of sparsity level on novel view synthesis. The results reveal that excessive denoising is suboptimal, since tokens with different artifact severities and scene complexities exhibit heterogeneous convergence behaviors and therefore require different degrees of refinement.}
    \label{fig:sparsity}
\end{figure*}

\end{document}